\documentclass{article}
\usepackage{iclr2027_conference,times}

\usepackage{amsmath,amsfonts,bm}

\def\eqref#1{equation~\ref{#1}}

\def\1{\bm{1}}

\DeclareMathAlphabet{\mathsfit}{\encodingdefault}{\sfdefault}{m}{sl}
\SetMathAlphabet{\mathsfit}{bold}{\encodingdefault}{\sfdefault}{bx}{n}

\usepackage{amssymb}
\usepackage{graphicx}
\usepackage{wrapfig}
\usepackage{verbatim}
\usepackage{hyperref}
\usepackage{url}
\usepackage[hangul]{kotex}
\usepackage[table]{xcolor}
\usepackage{multirow}
\usepackage{pifont}

\usepackage{cleveref}
\definecolor{citeblue}{RGB}{0,90,170}
\newcommand{\revA}[1]{#1}
\newcommand{\revB}[1]{#1}
\hypersetup{colorlinks=true, citecolor=black, linkcolor=black, urlcolor=black}

\makeatletter
\newcommand{\nofloattable}{\renewenvironment{table}[1][]{\def\@captype{table}}{}}
\makeatother

\renewcommand{\refname}{References}

\crefname{figure}{Figure}{Figures}
\crefname{table}{Table}{Tables}
\crefname{equation}{Eq.}{Eqs.}
\crefname{section}{Sec.}{Secs.}
\title{Raster-Free View Synthesis with Point-Anchored Geometric Embeddings}

\author{Daeyeon Kim$^{*}$\hspace{3.2em}Jinhyeok Kim$^{*}$\hspace{3.2em}Sunghyun Cho \\[2.4ex]
{\normalfont POSTECH} \\
{\normalfont\texttt{\{dkim011006, jh4011, s.cho\}@postech.ac.kr}} \\[0.6ex]
{\normalfont\small $^{*}$Equal contribution}
}

\iclrfinalcopy
\begin{document}

\maketitle

\begin{figure}[h!]
  \centering
  \includegraphics[page=1,width=\textwidth]{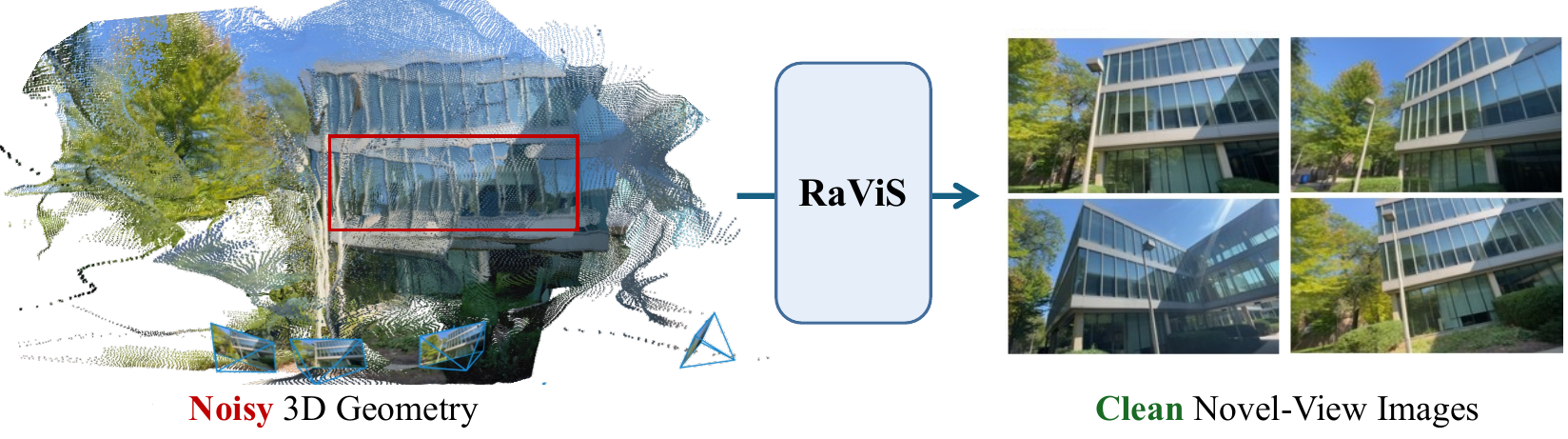}
  \caption{\textbf{RaViS} synthesizes novel views from the noisy 3D geometry estimated by a geometry foundation model (GFM). It never rasterizes this geometry into the image and uses it only to guide attention, so geometric errors do not turn into artifacts in the synthesized images.}
  \label{fig:teaser}
\end{figure}

\begin{abstract}
Geometry foundation models (GFMs) such as VGGT estimate camera poses and depth from multi-view images in a single forward pass, and recent feed-forward novel-view synthesis (NVS) methods build on this geometry by rasterizing it into the target view.
However, the estimated geometry inevitably contains small errors, and rasterization turns them directly into visible artifacts, such as objects appearing as overlapping copies.
We propose \textbf{RaViS}, a raster-free view synthesis model built on a simple principle of attending to the geometry rather than rasterizing it.
RaViS synthesizes the target view with a transformer and uses the estimated geometry only to tell attention how image patches are related in 3D.
To this end, we introduce a point-anchored geometric embedding that places each patch at its own estimated 3D point, so that attention between two patches depends on their relative 3D position and camera rotation.
\revA{Since the geometry only steers attention and is never rasterized, its errors are not copied into the image as structural artifacts such as overlapping copies or holes.}
To further inject 3D structure and semantics, we feed the synthesis transformer with the latent features that the GFM already computes while estimating the geometry.
Using only GFM-estimated camera poses, RaViS outperforms prior feed-forward methods on RealEstate10K and DL3DV and in zero-shot generalization.
On RealEstate10K, it even outperforms similarly sized baselines that have access to ground-truth camera poses.
Please see our website for more results: \href{https://daeyeonkr.github.io/publication/ravis/}{\textcolor{citeblue}{\nolinkurl{https://daeyeonkr.github.io/publication/ravis/}}}
\end{abstract}

\section{Introduction}

Novel-view synthesis (NVS) from multi-view images is a long-standing problem in computer vision, with applications spanning virtual reality~\citep{vrnerf}, autonomous driving~\citep{streetgaussians}, and robotics~\citep{gaussiangrasper}.
NeRF~\citep{nerf} and 3D Gaussian Splatting (3DGS)~\citep{3dgs} have become central to this area, achieving exceptional synthesis quality through differentiable rendering.
In practice, however, these methods require lengthy structure-from-motion with COLMAP~\citep{colmap} and per-scene optimization.
Enabling low-latency and high-quality NVS remains an important problem for real-world applications.

Recently, geometry foundation models (GFMs) such as VGGT~\citep{vggt,vggt_omega} have drawn considerable attention by predicting geometry within seconds in a single forward pass.
Instead of relying on 3D constraints such as triangulation, they predict camera poses and dense depth maps purely from data, and these together yield the 3D geometry of the scene.
While their camera poses are sometimes less precise than those from constraint-based pipelines, scaling up training data and model size has made GFM geometry accurate enough to build on.

Following this success, many recent methods perform NVS on top of GFMs.
Some rasterize 3D Gaussians predicted from GFM geometry~\citep{jiang_anysplatfeedforward_2025,da3,liu_worldmirroruniversal_2025}, while others refine the rasterized point-cloud image with the input images~\citep{pvsm}.
Free of COLMAP and per-scene optimization, they bring low-latency NVS within reach.
Still, both lines depend on rasterization and thus inherit the imperfections of the predicted geometry.
Because the estimated camera poses and depth are not perfectly accurate, the 3D points unprojected from them are frequently misaligned across views.
Rasterizing such geometry then turns these misalignments into visible artifacts, such as objects appearing as overlapping copies.
This raises our central research question: \emph{how can we synthesize realistic images from estimated geometry that contains errors?}

In this paper, we propose \textbf{RaViS} (Fig.~\ref{fig:teaser}), a novel framework built on a simple principle: \emph{attend to the geometry, do not rasterize it}.
Rather than rasterizing the estimated geometry, where even tiny errors surface as artifacts, RaViS synthesizes the target view implicitly with a transformer, using the geometry to guide how attention combines information across views based on the 3D relationships between patches.
This design lets the model learn from data how far to trust the geometry, instead of copying its errors into the image as overlapping copies or holes.

To synthesize a target view from multiple input images, the model needs to relate image patches across viewpoints. To capture these cross-view relationships, we introduce the Point-Anchored Geometric Embedding (PAGE), which uses the estimated geometry to encode where patches lie relative to one another in 3D and the camera orientations from which they are observed. These relationships guide attention when combining visual information across views. Unlike prior embeddings that encode only camera poses, PAGE also anchors each patch at its estimated 3D point, exposing the scene structure itself. The model learns to combine this geometric guidance with visual features to synthesize the target view.

We validate RaViS on RealEstate10K~\citep{re10k} and DL3DV~\citep{dl3dv}.
With GFM-estimated poses for all methods, it outperforms the strongest baseline by at least $1.4$\,dB PSNR on RealEstate10K and by up to $1.8$\,dB on DL3DV with 2 to 16 context views, and it transfers best to three unseen datasets~\citep{mipnerf360,f2nerf,localrf} without any fine-tuning.
Our ablations show that anchoring the embedding at the 3D point of each patch, rather than at the camera, gives a clear PSNR gain (Sec.~\ref{sec:exp-ablation}).

In summary, our contributions are as follows:
\begin{itemize}
  \item We propose RaViS, a novel NVS framework that attends to GFM geometry instead of rasterizing it, so that geometric errors are not imprinted on the output as artifacts. 
  \item We introduce PAGE, a point-anchored embedding that conditions every attention layer on the relative 3D position and camera rotation between patches.
  \item RaViS achieves state-of-the-art performance using GFM-estimated camera poses and even outperforms similarly sized baselines that have access to ground-truth poses.
\end{itemize}

\section{Related Work}
\textbf{View Synthesis with 3D Primitives.}
NeRF~\citep{nerf} and 3DGS~\citep{3dgs} reach photorealistic quality by optimizing a scene representation, which requires densely captured views, camera poses from structure-from-motion~\citep{colmap}, and a lengthy per-scene optimization.
Feed-forward methods amortize this cost by regressing the representation in a single forward pass~\citep{yu_pixelnerfneural_2021,lrm,gslrm,charatan_pixelsplat3d_2024,chen_mvsplatefficient_2024}, but they still assume accurate camera poses.
Geometry foundation models (GFMs) such as DUSt3R~\citep{dust3r} and VGGT~\citep{vggt,vggt_omega} remove this assumption by jointly predicting poses and dense geometry from uncalibrated images, and recent methods predict 3D Gaussians with a head attached to such a backbone~\citep{splatt3r,ye_nopose_2024,jiang_anysplatfeedforward_2025,liu_worldmirroruniversal_2025,da3}.
All of them render an explicit 3D representation, so even small errors in the predicted poses and geometry translate directly into rendering artifacts.
RaViS builds on the same GFM geometry but never rasterizes it into image content.

\textbf{Implicit View Synthesis.}
Another line of work synthesizes the target view directly with a transformer, without any explicit 3D representation~\citep{lfnr,srt}.
LVSM~\citep{jin_lvsmlarge_2025} shows that a plain transformer with minimal 3D inductive bias, conditioned only on Pl\"ucker ray embeddings, scales well and outperforms Gaussian-based feed-forward methods.
Follow-up works relax its pose supervision~\citep{jiang_rayzerselfsupervised_2025,wang_lessyou_2025} or reuse pretrained 3D features in latent form~\citep{lagernvs}.
Closest to our work, PVSM~\citep{pvsm} also exploits GFM geometry, rasterizing the unprojected context point cloud into the target camera and feeding the resulting point-cloud image to the synthesis model.
Since the geometry still reaches the model in rendered form, misaligned or missing points appear directly in its input, and the 3D structure is reduced to a single 2D projection.
RaViS instead never uses the geometry as image content and exposes the 3D geometry of every patch to every attention layer.

\textbf{Camera Positional Embedding.}
In multi-view transformers, the ``position'' of a token is determined by its camera.
The common practice of concatenating Pl\"ucker ray maps to the input~\citep{jin_lvsmlarge_2025} is an absolute embedding and thus depends on an arbitrarily chosen world frame.
Relative alternatives act inside attention in the spirit of RoPE~\citep{rope}, injecting the relative $SE(3)$ camera pose~\citep{repast,cape,gta} or, in PRoPE~\citep{prope}, the relative projective transform including intrinsics.
Later works refine how cameras and rays are encoded~\citep{dppe,urope,gray}.
These embeddings depend only on the cameras and pixel rays, not on the depth at which each patch actually lies, so they cannot express the 3D geometry of the scene.
RayRoPE~\citep{rayrope} does place each patch at a point along its ray, but it predicts this depth in every attention layer wherever it is unknown, such as for target views, and re-encodes keys and values for each query camera.
PAGE instead anchors each token at the 3D point of its patch, using a parameter-free per-token matrix that is computed once from the GFM geometry and plugs into standard attention like PRoPE.

\begin{figure}[t]
  \centering
  \includegraphics[width=\textwidth]{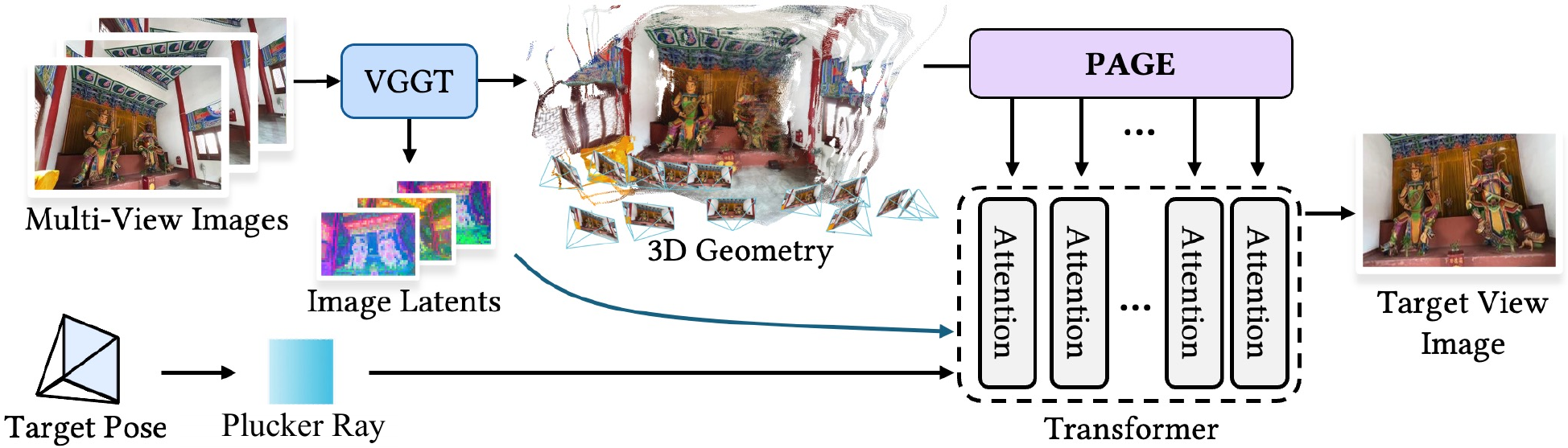}
  \caption{\textbf{Overview of RaViS.} A frozen GFM turns the context images into scene geometry and image latents. The latents and the Pl\"ucker rays of the target pose form the tokens of a decoder-only transformer, while the 3D points are never rasterized into the image and enter only through PAGE, which conditions every attention layer on the relative 3D position and rotation between patches.}
  \label{fig:method}
\end{figure}

\section{Method}
Given multi-view context images and a target camera, RaViS synthesizes the target view (Fig.~\ref{fig:method}).
A frozen GFM first estimates the scene geometry from the context images and extracts their visual features.
Every context and target image is then divided into patches, each of which becomes one token of our synthesis transformer.
Context tokens carry the GFM features and the Pl\"ucker ray embeddings of their camera, whereas target tokens carry only the ray embeddings of the target camera.
The transformer combines information across all tokens by self-attention and decodes the output target tokens into RGB patches.
The estimated geometry enters only this attention, through PAGE, which encodes the geometric relationship between every pair of tokens, so the geometry is never rasterized into the image.
We first describe geometry inference (Sec.~\ref{sec:geometry_inference}), then introduce PAGE (Sec.~\ref{sec:page}), and finally detail the synthesis network and its training (Sec.~\ref{sec:training}).

\subsection{Geometry Inference}
\label{sec:geometry_inference}
We adopt VGGT-$\Omega$~\citep{vggt_omega} as our geometry foundation model.
Given $V$ multi-view images $\{I_n \in \mathbb{R}^{3 \times H \times W}\}_{n=1}^{V}$, the model predicts, in a single feed-forward pass, a per-view depth map $D_n \in \mathbb{R}^{H \times W}$, camera intrinsics $K_n$, and an extrinsic $T_n \in SE(3)$:
\begin{equation}
\label{eq:geometry_model}
\{D_n, K_n, T_n\}_{n=1}^{V} = \mathcal{F}_{\text{geo}}(\{I_n\}_{n=1}^{V}),
\end{equation}
where $T_n = \left[\begin{smallmatrix} R_n & \boldsymbol{t}_n \\ \mathbf{0} & 1 \end{smallmatrix}\right]$ stacks the world-to-camera rotation $R_n \in SO(3)$ and translation $\boldsymbol{t}_n \in \mathbb{R}^3$.
Following VGGT~\citep{vggt}, the model expresses all of its predictions in the coordinate frame of the first image $I_1$, so that $R_1 = \mathbf{I}$ and $\boldsymbol{t}_1 = \boldsymbol{0}$.
Since which image comes first is arbitrary, the global frame in which the geometry lives is arbitrary as well.
\revA{RaViS uses no external camera parameters. The intrinsics and extrinsics of all context and target views, which enter PAGE and the Pl\"ucker rays, are the ones predicted by the GFM.}

Together, depth and camera parameters lift every pixel into the global frame. A pixel $\boldsymbol{u}$ of view $n$ with homogeneous coordinate $\bar{\boldsymbol{u}}$ is unprojected to a 3D point
\begin{equation}
\label{eq:unproject}
\boldsymbol{p}_n(\boldsymbol{u}) = R_n^{\top}\!\left( D_n(\boldsymbol{u})\, K_n^{-1} \bar{\boldsymbol{u}} - \boldsymbol{t}_n \right),
\end{equation}
yielding a dense point map $\boldsymbol{p}_n$ per view in the global frame.

Because a GFM predicts this geometry without explicit 3D constraints, its poses and depth may contain small errors, which a rasterization pipeline would carry directly into the synthesized image as artifacts.
We therefore use the geometry \emph{implicitly}, as a guide for attention.

A naive alternative is to feed the estimated 3D points to the transformer as absolute coordinates.
However, these coordinates depend on the arbitrary global frame, so a mere rotation or translation of the same scene changes every input, and thus the output.
This motivates a \emph{relative} representation of geometry that is invariant to such global transformations.

\subsection{Point-Anchored Geometric Embedding (PAGE)}
\label{sec:page}
Prior relative positional embeddings encode the relative \emph{camera} pose between tokens~\citep{cape,gta,prope}.
PAGE extends them so that each token carries the estimated \emph{3D point} of its patch, not just the pose of its camera.

\paragraph{Relative attention.}
Throughout this section, $i$ and $j$ index \emph{tokens} (image patches), in contrast to the view index $n$ used in Sec.~\ref{sec:geometry_inference}.
Token $i$ lies in view $n(i)$ and inherits its camera, so we abbreviate that view's parameters by the token index, writing $R_i := R_{n(i)}$, $\boldsymbol{t}_i := \boldsymbol{t}_{n(i)}$, $K_i := K_{n(i)}$, and $D_i := D_{n(i)}$.
Following recent relative embedding schemes~\citep{gta,prope}, we attach to each token a per-token embedding matrix $E_i$ that carries its geometry.
We transform the query $q_i$ of every token by $E_i^{\top}$, its key $k_i$ and value $v_i$ by $E_i^{-1}$, and the attention output $o_i$ by $E_i$, so that two tokens interact only through their relative geometry:
\begin{align}
o_i
&= E_{i}\,\text{Attention}\!\left(E_{i}^{\top}q_i,\; \{E_{j}^{-1}k_j\},\; \{E_{j}^{-1}v_j\}\right) \\
&= E_{i}\sum_j \operatorname*{softmax}_j\!\big((E_{i}^{\top}q_i)^{\top} E_{j}^{-1}k_j\big)\,E_{j}^{-1}v_j \\
&= \sum_j \operatorname*{softmax}_j\!\big(q_i^{\top}\, \underbrace{E_{i}E_j^{-1}}_{\text{relative}}\, k_j\big)\,\underbrace{E_{i}E_j^{-1}}_{\text{relative}}\, v_j.
\label{eq:relative_attn}
\end{align}
Tokens $i$ and $j$ thus interact only through the \emph{relative} term $E_{i}E_j^{-1}$, which stays unchanged when a common transformation is applied to the embeddings of all tokens.
Up to this point our formulation coincides with prior work. The difference is that previous methods instantiate $E_i$ with a \emph{camera}-only embedding, whereas we encode \emph{both camera and geometry}.

\paragraph{Geometry component.}
We define $E_i$ as a combination of a per-patch geometry component $G_i$ and a 2D rotary embedding.
$G_i$ is a per-patch analogue of a camera's world-to-camera projection. It defines a local coordinate frame that is \emph{anchored at the patch's own 3D point} $\boldsymbol{p}_i$ and oriented by the camera rotation $R_i$, and additionally carries the intrinsics $K_i$.
Replacing the usual camera center with the patch point $\boldsymbol{p}_i$ is what lets the relative term $G_iG_j^{-1}$ capture not only the camera pose but also the geometry.
Formally,
\begin{equation}
\label{eq:page_component}
G_i
= \tilde{K}_i \begin{bmatrix} R_i & -R_i\,\boldsymbol{p}_i \\ \mathbf{0} & 1 \end{bmatrix} \in \mathbb{R}^{4\times 4},
\end{equation}
where the \emph{anchor} $\boldsymbol{p}_i \in \mathbb{R}^3$ is the patch center $\boldsymbol{u}_i$ unprojected by Eq.~\ref{eq:unproject} with the mean depth $\bar{D}_i = \frac{1}{|\mathcal{P}_i|}\sum_{\boldsymbol{u}\in\mathcal{P}_i} D_i(\boldsymbol{u})$ over the pixels $\mathcal{P}_i$ of patch $i$ that carry a valid depth, $\boldsymbol{p}_i = R_i^{\top}\big( \bar{D}_i\, K_i^{-1} \bar{\boldsymbol{u}}_i - \boldsymbol{t}_i \big)$.
The block $\left[\begin{smallmatrix} R_i & -R_i\boldsymbol{p}_i \\ \mathbf{0} & 1 \end{smallmatrix}\right]$ maps a world point $\boldsymbol{X}$ to $R_i(\boldsymbol{X} - \boldsymbol{p}_i)$, moving the origin to $\boldsymbol{p}_i$ and rotating by $R_i$, while $\tilde{K}_i$ lifts $K_i$ to an invertible $4\times4$ matrix, $\tilde{K} = \left[\begin{smallmatrix} K & \mathbf{0} \\ \mathbf{0} & 1 \end{smallmatrix}\right]$.

\begin{wrapfigure}[15]{r}{0.4\textwidth}
  \centering
  \includegraphics[width=0.38\textwidth]{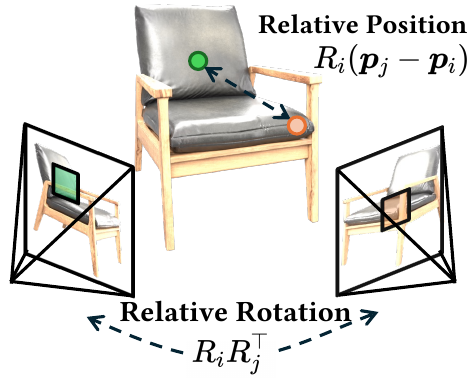}
  \caption{\textbf{Illustration of PAGE.} Each patch is anchored at its own 3D point, so two patches interact through the relative rotation of their cameras and the relative position of their points.}
  \label{fig:page}
\end{wrapfigure}
The relative information between two patches $i$ and $j$ is given by $G_iG_j^{-1}$, which expands as
\begin{align}
G_i G_j^{-1}
&= \tilde{K}_i
\begin{bmatrix} R_i & -R_i\,\boldsymbol{p}_i \\ \mathbf{0} & 1 \end{bmatrix}
\begin{bmatrix} R_j^{\top} & \boldsymbol{p}_j \\ \mathbf{0} & 1 \end{bmatrix}
\tilde{K}_j^{-1} \\
&= \tilde{K}_i
\begin{bmatrix} R_i R_j^{\top} & R_i\!\left( \boldsymbol{p}_j - \boldsymbol{p}_i \right) \\ \mathbf{0} & 1 \end{bmatrix}
\tilde{K}_j^{-1}.
\label{eq:relative_pose}
\end{align}
As illustrated in Fig.~\ref{fig:page}, the relative term consists of two blocks.
The upper-left block $R_iR_j^{\top}$ is the \emph{relative rotation} between the two views' cameras, while the upper-right block $R_i(\boldsymbol{p}_j - \boldsymbol{p}_i)$ is the \emph{relative position} of patch $j$'s point with respect to patch $i$'s.
\paragraph{$SE(3)$-invariance.}
The global frame of the GFM geometry is arbitrary. Choosing a different reference view moves all cameras and points by a common rigid transform $g \in SE(3)$ that maps a world point as $\boldsymbol{X} \mapsto Q\boldsymbol{X} + \boldsymbol{s}$, with rotation $Q \in SO(3)$ and translation $\boldsymbol{s} \in \mathbb{R}^3$.
Under this change, $R_i \mapsto R_iQ^{\top}$ and $\boldsymbol{p}_i \mapsto Q\boldsymbol{p}_i + \boldsymbol{s}$, so every component becomes $G_i\,g^{-1}$, and the common factor cancels in the relative term, $(G_i g^{-1})(G_j g^{-1})^{-1} = G_iG_j^{-1}$.
Intuitively, the difference $\boldsymbol{p}_j - \boldsymbol{p}_i$ rotates with the global frame while $R_i$ counter-rotates by the same amount, so $R_i(\boldsymbol{p}_j - \boldsymbol{p}_i)$, the position of patch $j$ \emph{as seen from} patch $i$, does not depend on how the coordinates are defined.
We additionally normalize the scene by its median patch depth, which removes the global scale ambiguity of the GFM geometry as well.
PAGE therefore retains the exact global-frame invariance of camera-level embeddings and gives every pair of patches its own relative geometry, whereas camera-level embeddings use the same camera term for all patch pairs of two views.

\paragraph{Embedding construction.}
Since $G_i$ is only $4\times4$, we follow PRoPE~\citep{prope} and build $E_i$ block-diagonally for each attention head of dimension $d$, devoting half of its channels to copies of $G_i$ and the other half to a 2D rotary embedding $\Phi_i$ of the patch's image coordinates:
\begin{equation}
E_i = \underbrace{G_i \oplus \cdots \oplus G_i}_{\text{geometry}} \;\oplus\; \underbrace{\Phi_i \oplus \cdots \oplus \Phi_i}_{\text{2D patch position}} \in  \mathbb{R}^{d\times d},
\end{equation}
where $\oplus$ is the direct sum, $A \oplus B = \left[\begin{smallmatrix} A & \mathbf{0} \\ \mathbf{0} & B \end{smallmatrix}\right]$.
$\Phi_i$ applies $SO(2)$ rotations whose angles are set by the pixel coordinates $(x_i, y_i)$ of the patch center, so its relative term $\Phi_i \Phi_j^{-1}$ depends only on the 2D offset between two patches in the image plane.
Because $\tilde{K}_i$ uses intrinsics normalized by the image size, context and target tokens on different patch grids are embedded consistently.

\paragraph{Anchors of target tokens.}
PAGE needs a 3D point for every token, but the depth of the target view is unknown.
We therefore project the context point maps (Eq.~\ref{eq:unproject}) into the target camera to obtain an approximate target depth, from which the target anchors are computed in the same way as for context patches.
Patches that receive no point, e.g., in disoccluded regions, fall back to the camera center.
This projected depth only places anchors inside attention and never becomes image content, so its holes and errors act as soft cues rather than being imprinted on the output.

\subsection{Synthesis Network and Training}
\label{sec:training}

\textbf{Latent Input.} Instead of raw RGB, which carries no explicit 3D cue, we feed the synthesis transformer with latent features that the frozen GFM already computes while estimating the geometry.
These features carry geometric and semantic information and require no separate image encoder.
For every context patch, a trainable DPT decoder~\citep{dpt} fuses the multi-scale tokens that feed the GFM depth head into the \emph{geometry feature} $f_{\text{geo}}$, and the \emph{appearance feature} $f_{\text{rgb}}$ comes from an early layer of the GFM image encoder, which still preserves local color and texture.
The two features are concatenated, linearly projected, and summed with the Pl\"ucker ray embedding of the context camera to form the input token $f_{\text{input}}$ of each context patch.

\textbf{Target View Synthesis} The target view is specified by its per-pixel Pl\"ucker rays $\boldsymbol{r}$, which are patchified into target tokens that carry no appearance.
Following LVSM~\citep{jin_lvsmlarge_2025}, a decoder-only transformer $\mathcal{T}$ processes the target tokens together with the tokens of all context views by full self-attention, with PAGE applied at every layer, and the output target tokens are linearly decoded into the image:
\begin{equation}
\label{eq:render}
\hat{I} = \mathcal{T}\!\left(f_{\text{input}},\, \boldsymbol{r}\,;\, \mathcal{G}\right),
\end{equation}
where $\mathcal{G}$ denotes the estimated scene geometry (camera parameters and patch anchors).
Importantly, the anchors never enter the network as absolute 3D coordinates, only \emph{relatively} through PAGE.

\textbf{Training Loss} With the GFM frozen, we train the DPT decoder and the transformer $\mathcal{T}$ to reconstruct the ground-truth target image $I_{\text{gt}}$ with an RGB reconstruction term and a perceptual term,
\begin{equation}
\label{eq:loss}
\mathcal{L} = \|\hat{I} - I_{\text{gt}}\|_2^2 \;+\; \lambda\, \mathcal{L}_{\text{perc}}\!\left(\hat{I},\, I_{\text{gt}}\right),
\end{equation}
where $\mathcal{L}_{\text{perc}}$ is the perceptual loss~\citep{perceptual} and $\lambda = 0.5$ balances the two terms.

\section{Experiment}
\label{sec:Experiment}
We report PSNR, SSIM~\citep{ssim}, and LPIPS~\citep{lpips} on RealEstate10K (Sec.~\ref{sec:exp-two-view}), on DL3DV with zero-shot transfer (Sec.~\ref{sec:exp-many-view}), and in ablations (Sec.~\ref{sec:exp-ablation}).

\subsection{Two-view Input Setting}
\label{sec:exp-two-view}

\textbf{Dataset and Protocol} We train on RealEstate10K (RE10K)~\citep{re10k} and evaluate on the NoPoSplat~\citep{ye_nopose_2024} benchmark, whose test scenes provide two context and three target views at $256\times256$, grouped into small, medium, and large overlap.
Our main protocol uses \emph{GFM-estimated camera poses}, the condition under which a GFM-based pipeline is deployed in practice.
All poses come from a VGGT-$\Omega$~\citep{vggt_omega} pass over all views, and RaViS takes depth and latents from a second pass over the context views only, so that the target image never influences the context features.
For reference, we also report the baselines with the dataset's \emph{GT camera poses}.

\textbf{Implementation Details} The frozen GFM is the 1B-parameter VGGT-$\Omega$, which receives context images upsampled to $512\times512$ ($16\times16$ patches), while targets are synthesized at $256\times256$ ($8\times8$ patches), giving $32\times32$ tokens per view.
We train the 24-layer, 768-wide synthesis transformer and the DPT decoder (205M parameters) for 100K iterations with GFM-estimated poses (Appendix~\ref{sec:appendix-training}).

\textbf{Baselines} We compare against two families of feed-forward methods on the same scenes and metrics.
\emph{Gaussian-splatting} methods, WorldMirror~\citep{liu_worldmirroruniversal_2025} and Depth Anything 3~\citep{da3}, rasterize predicted 3D Gaussians.
Being GFMs themselves, they use their own predicted poses, and we run their official checkpoints, trained on other data.
\emph{Implicit} methods, LVSM~\citep{jin_lvsmlarge_2025}, PVSM~\citep{pvsm}, and LagerNVS~\citep{lagernvs}, synthesize the target image with a transformer like ours, and we run their official RE10K checkpoints under both pose protocols, taking the depth for PVSM's point cloud from MapAnything~\citep{mapanything}.
LagerNVS ($\dagger$) fine-tunes its 1B-parameter GFM encoder, giving it about $5\times$ more trainable parameters than RaViS, so we compare with it at a matched budget in Sec.~\ref{sec:exp-many-view}.

\begin{table*}[t]
  \centering
  \resizebox{\textwidth}{!}{%
  \definecolor{deltadown}{HTML}{B03A2E}\definecolor{deltaup}{HTML}{1E8449}%
  \begin{tabular}{l|ccc|ccc|ccc}
  \hline
  \multicolumn{1}{c|}{} &
    \multicolumn{3}{c|}{\textbf{Small   Overlap}} &
    \multicolumn{3}{c|}{\textbf{Medium   Overlap}} &
    \multicolumn{3}{c}{\textbf{Large   Overlap}} \\
  \multicolumn{1}{c|}{\multirow{-2}{*}{\textbf{Model}}} &
    PSNR $\uparrow$ &
    SSIM $\uparrow$ &
    LPIPS $\downarrow$ &
    PSNR $\uparrow$ &
    SSIM $\uparrow$ &
    LPIPS $\downarrow$ &
    PSNR $\uparrow$ &
    SSIM $\uparrow$ &
    LPIPS $\downarrow$ \\ \hline
  \multicolumn{10}{c}{\textbf{\textit{GT Camera Pose}}} \\ \hline
  \textcolor{gray}{LVSM} &
    \textcolor{gray}{24.41} &
    \textcolor{gray}{0.815} &
    \textcolor{gray}{0.169} &
    \textcolor{gray}{27.44} &
    \textcolor{gray}{0.869} &
    \textcolor{gray}{0.124} &
    \textcolor{gray}{30.62} &
    \textcolor{gray}{0.916} &
    \textcolor{gray}{0.085} \\
  \textcolor{gray}{PVSM} &
    \textcolor{gray}{23.78} &
    \textcolor{gray}{0.801} &
    \textcolor{gray}{0.176} &
    \textcolor{gray}{26.32} &
    \textcolor{gray}{0.854} &
    \textcolor{gray}{0.130} &
    \textcolor{gray}{28.65} &
    \textcolor{gray}{0.896} &
    \textcolor{gray}{0.094} \\
  \textcolor{gray}{LagerNVS$^\dagger$} &
    \textcolor{gray}{25.83} &
    \textcolor{gray}{0.846} &
    \textcolor{gray}{0.140} &
    \textcolor{gray}{28.94} &
    \textcolor{gray}{0.892} &
    \textcolor{gray}{0.100} &
    \textcolor{gray}{32.27} &
    \textcolor{gray}{0.933} &
    \textcolor{gray}{0.066} \\ \hline

  \multicolumn{10}{c}{\textbf{\textit{GFM-estimated Camera Pose}}} \\ \hline
  Depth Anything 3 &
    {14.83} &
    {0.463} &
    {0.474} &
    {16.16} &
    {0.501} &
    {0.405} &
    {17.43} &
    {0.525} &
    {0.346} \\
  WorldMirror &
    {18.34} &
    {0.652} &
    {0.297} &
    {20.42} &
    {0.709} &
    {0.241} &
    {22.53} &
    {0.754} &
    {0.196} \\
  LVSM &
    {23.83} &
    {0.800} &
    {0.175} &
    \underline{26.69} &
    {0.855} &
    {0.129} &
    \underline{29.34} &
    \underline{0.898} &
    {0.092} \\
  PVSM &
    {23.77} &
    \underline{0.802} &
    {0.175} &
    {26.26} &
    \underline{0.856} &
    {0.129} &
    {28.34} &
    {0.892} &
    {0.095} \\
  LagerNVS$^\dagger$ &
    \underline{23.95} &
    {0.785} &
    \underline{0.161} &
    {26.32} &
    {0.830} &
    \underline{0.121} &
    {29.21} &
    {0.879} &
    \underline{0.084} \\
  \rowcolor[HTML]{E8F1FB}
  RaViS (Ours) &
    \textbf{25.40} &
    \textbf{0.839} &
    \textbf{0.153} &
    \textbf{28.09} &
    \textbf{0.883} &
    \textbf{0.114} &
    \textbf{30.79} &
    \textbf{0.922} &
    \textbf{0.079} \\ \hline
  \end{tabular}%
  }
  \caption{\textbf{Quantitative results on RealEstate10K.} Methods in \textcolor{gray}{gray} are \emph{given} ground-truth (GT) camera poses, unlike RaViS, and are left out of the ranking. $^\dagger$LagerNVS fine-tunes its entire GFM encoder and has about $5\times$ more trainable parameters than RaViS. \textbf{Bold} and \underline{underline} denote the best and second-best results among methods with GFM-estimated poses. \revA{We evaluate all baselines from their official checkpoints on $256{\times}256$ images.}
  }
  \label{tab:quant-re10k}
  \end{table*}

\begin{figure}[t]
  \centering
  \includegraphics[width=\textwidth]{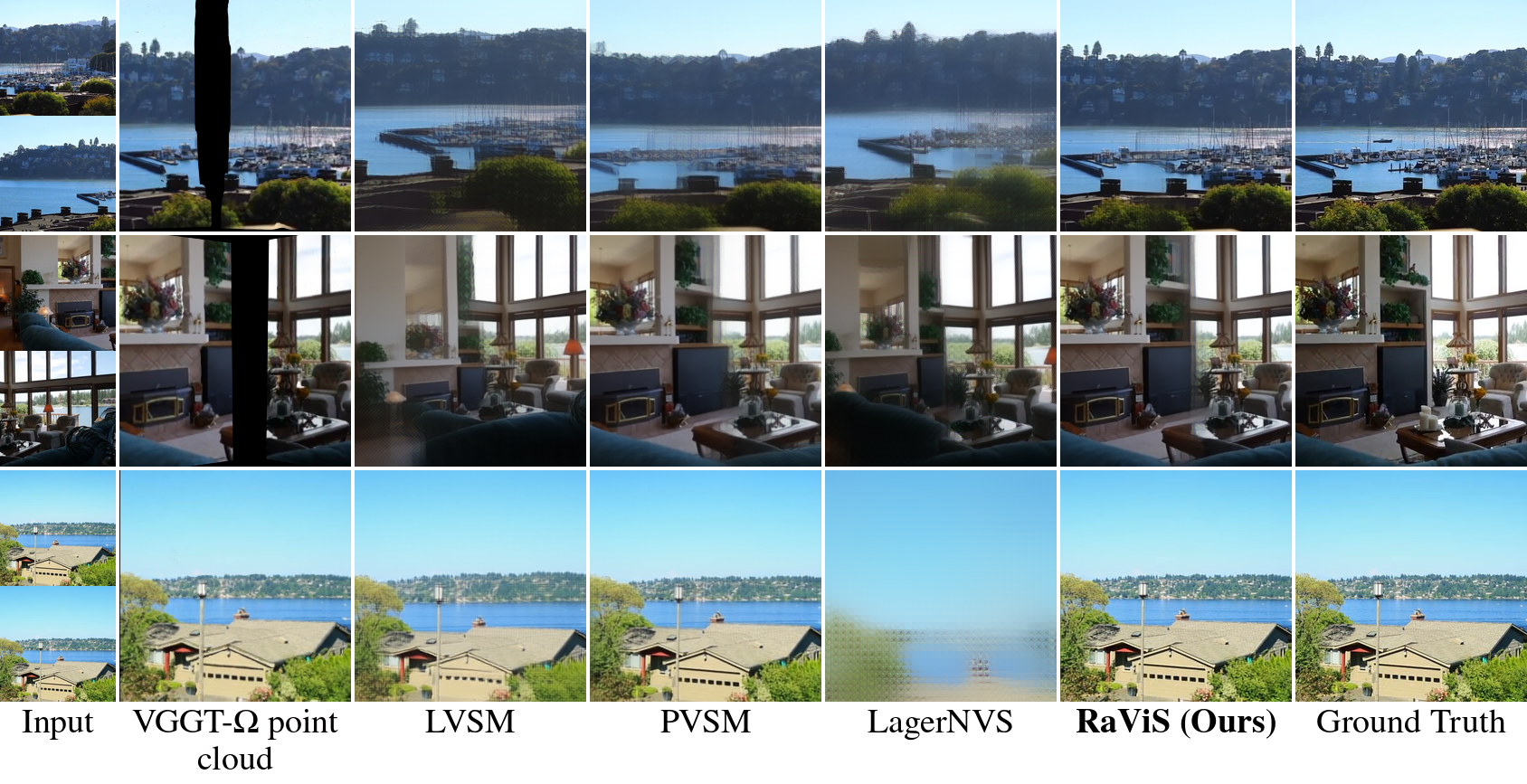}
  \caption{\textbf{Qualitative comparison on RealEstate10K under GFM-estimated camera poses.} All methods receive the two context views on the left. \revB{The VGGT-$\Omega$ point cloud, rendered from the same depth and poses as RaViS, shows holes, misalignments, and ghosted copies.} \revB{LVSM, PVSM, and LagerNVS blur or distort fine details,} while RaViS stays sharp and closest to the ground truth.}
  \label{fig:qualitative-re10k}
\end{figure}

\textbf{Results} Under GFM-estimated poses, RaViS achieves the best result in every overlap setting and on every metric of Table~\ref{tab:quant-re10k}, exceeding every baseline, including the much larger LagerNVS, by at least $1.4$\,dB PSNR.
LVSM and LagerNVS are sensitive to the pose source, losing up to $1.3$ and $3.1$\,dB relative to their GT-pose results, whereas PVSM, whose depth is re-estimated for each pose source, changes by at most $0.3$\,dB.
Although RaViS relies only on the less accurate GFM-estimated poses, it still outperforms every method of comparable size that is \emph{given} GT poses, and only LagerNVS with GT poses and $5\times$ more trainable parameters is higher.
The Gaussian-splatting methods stay $7.1$ to $13.4$\,dB behind, which is consistent with rasterization errors limiting them, although they are also trained on different data.
Fig.~\ref{fig:qualitative-re10k} shows the same pattern qualitatively, where the baselines blur or lose structures that RaViS keeps sharp.
These results support our premise that geometry which only guides attention, rather than being rasterized, lets the model tolerate geometric errors.
Appendix~\ref{sec:appendix-qualitative} shows this on targets where the GFM geometry is clearly wrong.

\begin{figure}[t]
  \nofloattable
  
\begin{table}[t]
  \centering
  \resizebox{\textwidth}{!}{%
  \begin{tabular}{l|ccc|ccc|ccc}
  \hline
  \multirow{2}{*}{\textbf{Model}} &
    \multicolumn{3}{c|}{\textbf{2 Context Views}} &
    \multicolumn{3}{c|}{\textbf{4 Context Views}} &
    \multicolumn{3}{c}{\textbf{16 Context Views}} \\
  & PSNR $\uparrow$ & SSIM $\uparrow$ & LPIPS $\downarrow$ & PSNR $\uparrow$ & SSIM $\uparrow$ & LPIPS $\downarrow$ & PSNR $\uparrow$ & SSIM $\uparrow$ & LPIPS $\downarrow$ \\ \hline
  LVSM & 14.58 & 0.382 & 0.599 & 16.73 & 0.457 & 0.489 & \underline{20.92} & \underline{0.625} & \underline{0.301} \\
  PVSM & \underline{15.97} & \underline{0.427} & 0.552 & 16.74 & 0.439 & 0.517 & 16.54 & 0.423 & 0.543 \\
  LagerNVS$^\dagger$ & 15.95 & 0.427 & \underline{0.538} & \underline{17.52} & \underline{0.476} & \underline{0.451} & 20.13 & 0.574 & 0.324 \\
  \rowcolor[HTML]{E8F1FB}
  RaViS (Ours) & \textbf{16.97} & \textbf{0.483} & \textbf{0.465} & \textbf{19.15} & \textbf{0.567} & \textbf{0.350} & \textbf{22.68} & \textbf{0.702} & \textbf{0.214} \\ \hline
  \end{tabular}%
  }
  \caption{\textbf{Novel view synthesis on DL3DV with a varying number of context views.} All baselines are re-trained by us under a setting identical to ours (data, view sampling, resolution, schedule, loss, frozen GFM, and GFM-estimated poses). $^\dagger$To keep the number of trainable parameters comparable, we keep LagerNVS's GFM encoder frozen and train only its later layers.}
  \label{tab:quant-dl3dv}
\end{table}

  \vspace{0.5em}
  \begin{table}[t]
  \centering
  \resizebox{\textwidth}{!}{%
  \begin{tabular}{l|ccc|ccc|ccc}
  \hline
  \multirow{2}{*}{\textbf{Model}} &
    \multicolumn{3}{c|}{\textbf{MipNeRF360}} &
    \multicolumn{3}{c|}{\textbf{Free}} &
    \multicolumn{3}{c}{\textbf{Hike}} \\
  & PSNR $\uparrow$ & SSIM $\uparrow$ & LPIPS $\downarrow$ & PSNR $\uparrow$ & SSIM $\uparrow$ & LPIPS $\downarrow$ & PSNR $\uparrow$ & SSIM $\uparrow$ & LPIPS $\downarrow$ \\ \hline
  LVSM        & 19.18 & 0.434 & 0.448 & \underline{19.40} & \underline{0.533} & 0.373 & \underline{18.24} & \underline{0.347} & 0.453 \\
  PVSM        & 19.19 & \underline{0.434} & 0.445 & 18.64 & 0.502 & 0.392 & 17.18 & 0.277 & 0.539 \\
  LagerNVS$^\dagger$ & \underline{19.48} & 0.426 & \underline{0.423} & 19.17 & 0.507 & \underline{0.366} & 18.01 & 0.310 & \underline{0.450} \\
  \rowcolor[HTML]{E8F1FB}
  RaViS (Ours) & \textbf{20.87} & \textbf{0.522} & \textbf{0.327} & \textbf{21.05} & \textbf{0.616} & \textbf{0.283} & \textbf{19.20} & \textbf{0.423} & \textbf{0.384} \\ \hline
  \end{tabular}%
  }
  \caption{\textbf{Zero-shot generalization with 4 context views.} All models, including the re-trained baselines, are trained on DL3DV only (Table~\ref{tab:quant-dl3dv}) and evaluated on unseen datasets with GFM-estimated poses, without any fine-tuning. \textbf{Bold} and \underline{underline} mark the best and second-best results.}
  \label{tab:zeroshot}
\end{table}

\end{figure}

\subsection{Multi-view Input Setting}
\label{sec:exp-many-view}

\begin{figure}[t]
  \centering
  \includegraphics[width=\textwidth]{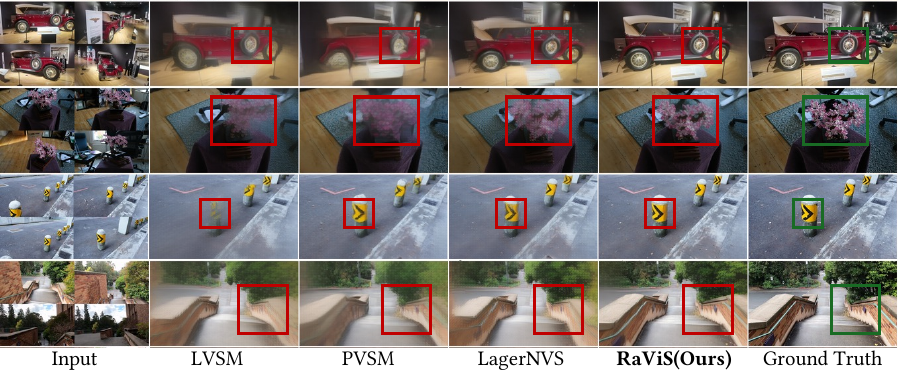}
  \caption{\textbf{Qualitative results with 4 context views} on DL3DV (first row) and zero-shot on MipNeRF360, Free, and Hike (other rows). The baselines blur, distort, or wash out fine structures such as the wheel spokes, the blossoms, the road bollard, and the stairs, while RaViS recovers them.}
  \label{fig:qualitative-dl3dv-zero-shot}
\end{figure}

\textbf{Dataset and Protocol} We next study a varying number of context views on DL3DV-10K~\citep{dl3dv}, training on about 10K scenes and evaluating on the 140 held-out test scenes of Long-LRM~\citep{longlrm} at a resolution of $256\times448$.
We train from scratch for 50K iterations, drawing the number of context views from $\{2, 4, 8, 16\}$ as in DVSM~\citep{dvsm}, with all other settings as in Sec.~\ref{sec:exp-two-view} (Appendix~\ref{sec:appendix-training}).
At test time, every 8th frame is held out as a target and $N \in \{2, 4, 16\}$ context views are chosen from the rest by $K$-means clustering of the camera centers.

\textbf{Baselines} Since the public checkpoints of LVSM, PVSM, and LagerNVS differ in data, resolution, number of views, and compute, we re-train them in our codebase under a setting \emph{identical} to ours (Table~\ref{tab:quant-dl3dv}) with a comparable number of trainable parameters.
All methods receive the same GFM-estimated poses and take any geometry from the same frozen VGGT-$\Omega$.
LagerNVS ($\dagger$) freezes this encoder instead of fine-tuning it and trains only its later layers.
To help it converge, we feed it Pl\"ucker rays, RGB patches, and early features of a separate DINOv3~\citep{dinov3}.

\textbf{Results on DL3DV} As shown in Table~\ref{tab:quant-dl3dv}, RaViS outperforms the re-trained baselines on every metric for every number of context views.
With 4 context views, RaViS improves over the best baseline by $1.6$\,dB PSNR and reduces LPIPS from $0.451$ to $0.350$.
The margin grows to $1.8$\,dB with 16 views, and RaViS still leads by $1.0$\,dB with only 2 views, where much of the target is unobserved.
With 4 or more views, it beats every baseline in PSNR on all 140 test scenes.
PVSM is the one baseline that barely benefits from more context views ($16.0$, $16.7$, and $16.5$\,dB for 2, 4, and 16 views), although it is the strongest baseline with two views.
It is also the only method that consumes the geometry as a rasterized point-cloud image, whose PSNR against the target rises only from $10.9$ to $13.7$\,dB from 2 to 16 views.
When the context views are instead sampled as in training, so that every target lies inside the covered range, this PSNR even drops from $16.8$ to $13.9$\,dB, suggesting that small depth disagreements between views accumulate in the rendering.
RaViS attends to the same geometry instead of rasterizing it, so these errors remain soft cues, not visible artifacts.

\textbf{Zero-shot Generalization} We evaluate the DL3DV-trained models without fine-tuning on MipNeRF360~\citep{mipnerf360}, Free~\citep{f2nerf}, and Hike~\citep{localrf}, holding out every 8th frame (every 10th for Hike) as targets, selecting 16 context views as above, and rendering each target from its 4 nearest context views.
All images are resized and center-cropped to the training resolution of $256\times448$, since PVSM does not transfer to other aspect ratios.
As shown in Table~\ref{tab:zeroshot}, RaViS transfers best on all three datasets and on every metric, beating the strongest baseline by $1.39$, $1.65$, and $0.96$\,dB PSNR and every baseline on 19 of the 20 test scenes, suggesting that the advantage is not specific to DL3DV.
Fig.~\ref{fig:qualitative-dl3dv-zero-shot} confirms this qualitatively, as RaViS recovers fine structures, such as the blossoms and the road bollard, that the baselines blur or distort.

\subsection{Ablation}
\label{sec:exp-ablation}
We ablate PAGE and the latent input in the two-view setting, training every variant from scratch for 10K iterations on a single GPU, so absolute numbers are lower than in Table~\ref{tab:quant-re10k}.

\begin{table}[t]
  \centering
  \small
  \setlength{\tabcolsep}{5pt}
  \begin{tabular}{l|cc|ccc}
  \hline
  \textbf{Geometric embedding in attention} & \textbf{Cam.} & \textbf{3D pos.} & PSNR $\uparrow$ & SSIM $\uparrow$ & LPIPS $\downarrow$ \\ \hline
  None (2D patch position only)                        &            &            & 23.01 & 0.732 & 0.231 \\
  Camera rotation only                                 & \checkmark &            & 23.65 & 0.760 & 0.215 \\
  GTA~\citep{gta} (relative camera pose)               & \checkmark &            & 23.73 & 0.762 & 0.215 \\
  PRoPE~\citep{prope} (relative camera projection)     & \checkmark &            & \underline{23.80} & \underline{0.765} & \underline{0.213} \\
  \rowcolor[HTML]{E8F1FB}
  PAGE (Ours)                                          & \checkmark & \checkmark & \textbf{24.44} & \textbf{0.791} & \textbf{0.194} \\ \hline
  \end{tabular}
  \caption{\textbf{Ablation on PAGE} on RealEstate10K. We vary only the geometric part of the attention embedding and keep the 2D rotary part $\Phi_i$, the input tokens, and the training recipe fixed. Cam.\ and 3D pos.\ mark whether the embedding encodes the camera and the per-patch 3D point.}
  \label{tab:ablation-page}
\end{table}

\textbf{PAGE} Table~\ref{tab:ablation-page} varies only the geometric part of the attention embedding.
Without it, the model must infer cross-view relations from Pl\"ucker rays alone and reaches $23.01$\,dB, and camera-level embeddings such as GTA~\citep{gta} and PRoPE~\citep{prope} lift this to $23.65$--$23.80$\,dB.
Anchoring each token at its own 3D point roughly doubles this gain, as PAGE reaches $24.44$\,dB and beats PRoPE on $85\%$ of the test scenes, so the per-patch 3D position is the key ingredient.

\begin{table}[t]
  \centering
  \small
  \setlength{\tabcolsep}{6pt}
  \begin{tabular}{l|ccc}
  \hline
  \textbf{Context token input} & PSNR $\uparrow$ & SSIM $\uparrow$ & LPIPS $\downarrow$ \\ \hline
  RGB                                                   & 22.08 & 0.713 & 0.260 \\
  $f_{\text{rgb}}$                                      & \underline{23.93} & \underline{0.781} & \underline{0.212} \\
  $f_{\text{rgb}}$ + $f_{\text{geo}}$ (Ours)             & \textbf{24.44} & \textbf{0.791} & \textbf{0.194} \\ \hline
  \end{tabular}
  \caption{\textbf{Ablation on the latent input} on RealEstate10K, with PAGE and the training recipe fixed. $f_{\text{rgb}}$ and $f_{\text{geo}}$ are the appearance and geometry features of Sec.~\ref{sec:training}.}
  \label{tab:ablation-input}
\end{table}

\textbf{Latent Input} Table~\ref{tab:ablation-input} varies the context-token input with PAGE fixed.
Raw RGB patches instead of GFM features lower PSNR by $2.4$\,dB and are worse on $99\%$ of the test scenes.
The appearance feature $f_{\text{rgb}}$ alone recovers most of this gap, and the geometry feature $f_{\text{geo}}$ adds a further $0.5$\,dB.

\begin{table}[t]
  \centering
  \small
  \setlength{\tabcolsep}{4pt}
  \begin{tabular}{l|c|cccc}
    \hline
    Method & None & Pixel noise & Missing anchors & Block outliers & Low-freq.\ error \\
    \hline
    PVSM~\citep{pvsm} & 26.27 & 22.50 & 25.84 & 25.75 & 25.18 \\
    RaViS (Ours) & \textbf{28.28} & \textbf{25.88} & \textbf{27.72} & \textbf{27.05} & \textbf{26.26} \\
    \hline
  \end{tabular}
  \caption{\revB{\textbf{PSNR under controlled perturbations of the GFM geometry} on RealEstate10K (600 scenes) with poses and latent features fixed, at the strongest level of each perturbation. Columns are ordered by the gap between RaViS and PVSM.}}
  \label{tab:perturb-main}
\end{table}

\revB{\textbf{Geometry Errors} To measure the effect of geometry errors in a controlled way, we fix the poses and latent features and inject different types of errors into the GFM geometry only, namely per-pixel depth noise, missing target anchors, block outliers, and low-frequency depth errors that smoothly rescale the depth over large regions. Table~\ref{tab:perturb-main} shows that RaViS gives the highest quality under every perturbation, and Appendix~\ref{sec:appendix-perturb} reports all strengths together with visual examples.}

\section{Conclusion}
We asked how to synthesize realistic images from geometry that contains errors, and answered that such geometry should guide attention rather than be rasterized into pixels.
RaViS realizes this principle through PAGE, which anchors the positional embedding of each token at the 3D point of its own patch instead of at its camera, so that any two patches interact through their relative rotation and their relative 3D displacement.
\revA{Since the geometry is not rasterized, its errors do not appear as structural artifacts such as overlapping copies or holes, and RaViS gives the highest quality under every geometry perturbation we test.}
Using only GFM-estimated cameras, RaViS leads on every metric of five benchmarks.
In our ablations, anchoring each token at its own 3D point roughly doubles the PSNR gain of camera-level embeddings.

\textbf{Limitation.} RaViS inherits whatever the frozen GFM predicts.
It tolerates the small errors that GFMs make in practice, but a grossly wrong pose or depth would still misplace the anchors, and modeling their uncertainty is a natural next step.
Target anchors are also approximate, as they come from projecting the context point maps, and patches without a point fall back to the camera center.
Finally, a patch that straddles a depth discontinuity receives one anchor between the two surfaces, and giving such patches multiple anchors is left for future work.

\subsubsection*{Acknowledgments}
This work was supported in part by the National Research Foundation of Korea (NRF) grant funded by the Korea government (MSIT) (No. RS-2026-25492695); in part by the Institute of Information \& Communications Technology Planning \& Evaluation (IITP) grant funded by the Korea government (MSIT) (No. RS-2026-25517417, Development of Compression, Reconstruction, and Rendering Technologies for Free-viewpoint Media; No. RS-2019-II191906, Artificial Intelligence Graduate School Program (POSTECH)); and in part by the Basic Science Research Program through the NRF funded by the Ministry of Education (No. RS-2022-NR070870).

\subsection*{AI use statement}
In this work, we used generative AI tools to assist in writing proofs, to propose or refine hypotheses, to implement methods, to assist with translation, and to interpret results.
We have not used generative AI tools to formulate mathematical claims, to provide critical ingredients for proving them, to help develop theoretical models or conceptual frameworks, to design or give feedback on the research methodology or experiments, or to support qualitative and thematic data analysis.
Generating synthetic data sets and cleaning or reformatting datasets are not applicable to this work.

Additionally, we used generative AI tools to brainstorm, to search for information, to identify and summarize relevant literature, to create or edit software code, to create figures from the authors' hand-drawn sketches, to edit the paper for readability, and to format references.
We have reviewed all AI-assisted work, and the authors verified the code and checked the experimental results produced with generative AI.
We take responsibility for the final content of this work, including text, claims or artifacts produced with the aid of generative AI.

\clearpage
\bibliography{iclr2027_conference}
\bibliographystyle{iclr2027_conference}

\clearpage
\appendix
\section{Training Details}
\label{sec:appendix-training}
This section collects the optimization and view-sampling details of the two settings in Sec.~\ref{sec:Experiment}.

\textbf{Two-view setting (RealEstate10K)} We train with AdamW~\citep{adamw} ($\beta_1{=}0.9$, $\beta_2{=}0.95$, weight decay $0.05$) for 100K iterations with a batch size of 256 scenes, a peak learning rate of $4\times10^{-4}$ with 3K warm-up iterations followed by cosine decay, gradient clipping at $1.0$, and bfloat16 mixed precision on four NVIDIA B200 GPUs.
Following LVSM~\citep{jin_lvsmlarge_2025}, each training sample is a window of 25 to 192 frames whose two end frames serve as context views, with two target views drawn from inside the window.

\textbf{Multi-view setting (DL3DV)} The model is trained from scratch for 50K iterations with a peak learning rate of $2\times10^{-4}$, and all remaining hyper-parameters follow the two-view setting.
Context images are again upsampled by a factor of two before entering the GFM.
At every iteration the number of context views $N$ is drawn from $\{2, 4, 8, 16\}$, consecutive context frames are separated by a random stride of 1 to 16 frames, and $\min(N, 4)$ target views are sampled from the frame range covered by the context views.
Because our decoder processes each target view together with all context tokens, the cost of a scene grows with $N$, so we adapt the number of scenes per batch to keep the number of processed views per iteration constant.
At test time all context views are fed at once.

\section{Comparison with RayRoPE}
\label{sec:appendix-rayrope}
\revA{RayRoPE~\citep{rayrope}, published at ECCV 2026, is concurrent with our work. Table~\ref{tab:appendix-rayrope} compares PAGE with it in the setting of Table~\ref{tab:ablation-page}, including inference time and training memory measured on one B200 GPU with two context and three target views. RayRoPE re-encodes keys and values in the frame of each query camera, so attention is split per query camera and the re-encoded keys and values of every camera are stored for backpropagation. PAGE computes attention once in a single frame and matches the quality of RayRoPE at a lower cost.}

\begin{table}[h]
  \centering
  \caption{\revA{\textbf{PAGE vs.\ RayRoPE} on RealEstate10K (10K iterations). Inference time is per scene, and training memory is the peak at batch size 4.}}
  \label{tab:appendix-rayrope}
  \small
  \setlength{\tabcolsep}{4pt}
  \begin{tabular}{lccccc}
    \hline
    Embedding & Inference (ms) $\downarrow$ & Memory (GB) $\downarrow$ & PSNR $\uparrow$ & SSIM $\uparrow$ & LPIPS $\downarrow$ \\
    \hline
    RayRoPE & 403 & 72.8 & 24.39 & \textbf{0.792} & \textbf{0.193} \\
    RayRoPE with projected target depth & 403 & 73.0 & 24.36 & \textbf{0.792} & 0.194 \\
    PAGE (Ours) & \textbf{220} & \textbf{41.2} & \textbf{24.44} & 0.791 & 0.194 \\
    \hline
  \end{tabular}
\end{table}

\section{Incomplete Target Geometry}
\label{sec:appendix-fallback}
\begin{figure}[h]
  \centering
  \includegraphics[width=\textwidth]{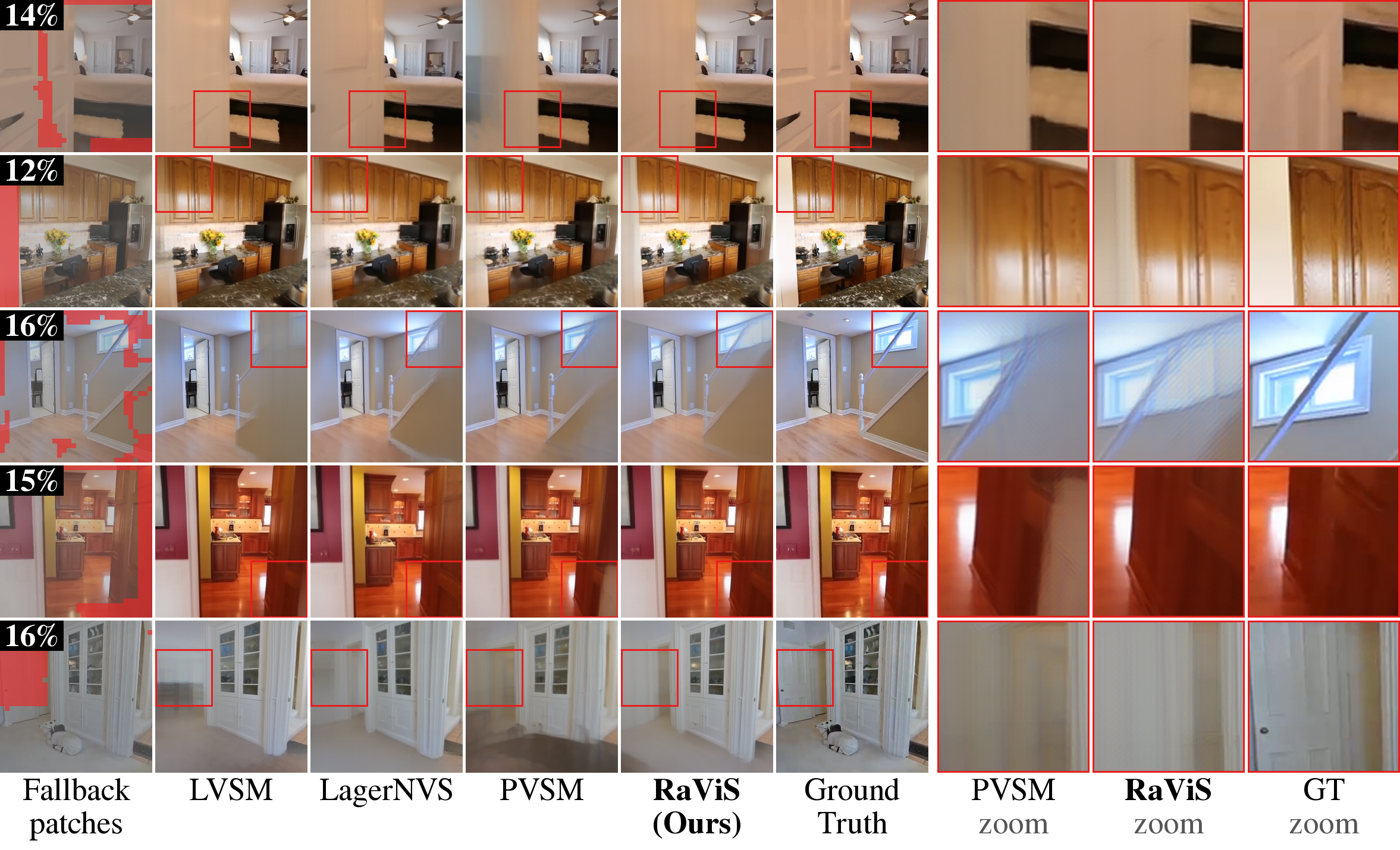}
  \caption{\revA{\textbf{Targets with many fallback patches} (RealEstate10K, GFM-estimated poses). The first column marks the fallback patches in red, with their share in the corner. The red boxes mark the window with the most fallback patches, enlarged on the right. In the fallback regions of these targets, RaViS reaches 23.5\,dB PSNR against 18.0, 19.6, and 17.8\,dB for LVSM, LagerNVS, and PVSM.}}
  \label{fig:appendix-fallback}
\end{figure}

\revA{A target patch falls back to a camera-centered anchor when fewer than $10\%$ of its pixels receive projected context depth.
We classify every $8{\times}8$ target patch of the RealEstate10K test set ($16{,}398$ targets, GFM-estimated poses) with exactly this rule into fallback patches, valid patches on a depth boundary (relative depth spread $(p_{90}-p_{10})/\mathrm{median} > 0.2$ within the patch), and the remaining valid patches, and apply the same masks to all methods.
Fallback patches are rare, $1.8\%$ of all patches and $3.1\%$ in the small-overlap range, and Table~\ref{tab:appendix-fallback} shows that RaViS is the best method in all three regions, including the fallback region.
With the anchor at the camera center, PAGE reduces to the camera-level PRoPE for that patch, so the patch keeps its ray direction and camera pose without committing to a wrong 3D point, and attention to the neighboring target patches with valid anchors fills it in.
To isolate PAGE, Table~\ref{tab:appendix-fallback-arms} applies the same region masks to the models of Table~\ref{tab:ablation-page} and the RayRoPE model of Appendix~\ref{sec:appendix-rayrope}, which differ only in the geometric embedding of attention.
PAGE is the best embedding in all three regions and exceeds the camera-level PRoPE by $0.47$\,dB on depth boundaries, where per-patch anchors place foreground and background patches at different 3D points while PRoPE assigns one transformation to the whole image.
In the fallback region, the embedding of the patch itself equals PRoPE, yet PAGE is still $0.18$\,dB higher, since the neighboring patches with valid anchors gather more accurate context information.
Fig.~\ref{fig:appendix-fallback} shows targets with many fallback patches.}

\begin{table}[h]
  \centering
  \caption{\revA{\textbf{PSNR by target region for the geometric-embedding ablation} (RealEstate10K, 10K iterations, Table~\ref{tab:ablation-page}). Only the embedding differs between models, and the same masks are applied to all.}}
  \label{tab:appendix-fallback-arms}
  \small
  \begin{tabular}{lcccccc}
    \hline
    Region & Share & None & GTA & PRoPE & RayRoPE & PAGE \\
    \hline
    Valid anchor, interior & $85.6\%$ & 23.50 & 24.28 & 24.35 & 25.05 & \textbf{25.07} \\
    Valid anchor, depth boundary & $12.6\%$ & 21.29 & 21.91 & 21.98 & 22.39 & \textbf{22.45} \\
    Fallback & $1.8\%$ & 21.58 & 21.71 & 21.79 & 21.87 & \textbf{21.97} \\
    \hline
  \end{tabular}
\end{table}

\begin{table}[h]
  \centering
  \caption{\revA{\textbf{PSNR by target region} on RealEstate10K with GFM-estimated poses. The same patch masks are applied to all methods.}}
  \label{tab:appendix-fallback}
  \small
  \begin{tabular}{lccccc}
    \hline
    Region & Share & LVSM & LagerNVS & PVSM & RaViS \\
    \hline
    Valid anchor, interior & $85.6\%$ & 27.49 & 25.19 & 27.01 & \textbf{29.01} \\
    Valid anchor, depth boundary & $12.6\%$ & 24.80 & 23.09 & 24.11 & \textbf{26.15} \\
    Fallback & $1.8\%$ & 23.39 & 23.43 & 23.27 & \textbf{24.04} \\
    \hline
  \end{tabular}
\end{table}

\section{Further Analysis of PAGE}
\label{sec:appendix-page-analysis}
\revA{We analyze how PAGE behaves when the GFM geometry is inaccurate or missing, on all RealEstate10K test targets with the models of Table~\ref{tab:ablation-page}, which differ only in the geometric embedding.

\textbf{Geometry errors.}
To measure how inaccurate the GFM geometry is for a target, we rasterize the VGGT-$\Omega$ point cloud, built from the same depth and poses that PAGE receives, at the target view and compute its PSNR against the ground truth over the covered pixels, so that a low PSNR indicates misplaced points.
We split the targets into three equally sized groups by this PSNR.
Table~\ref{tab:appendix-geoerr} shows that PAGE is the best embedding in every group.
Its gain over PRoPE decreases from $0.79$\,dB in the most accurate group to $0.45$\,dB in the least accurate group, and is still $0.18$\,dB for the least accurate $10\%$ of the targets.

\textbf{Occlusions.}
A target patch whose region is occluded or unobserved in the context views receives no projected depth and falls back to the camera center.
Table~\ref{tab:appendix-fbshare} groups the targets by the share of such fallback patches.
PAGE is the best embedding in every group and is still $0.39$\,dB above PRoPE when more than $20\%$ of the target patches ($36\%$ on average) fall back.}

\begin{table}[h]
  \centering
  \caption{\revA{\textbf{PSNR by accuracy of the GFM geometry} (RealEstate10K, 10K iterations, Table~\ref{tab:ablation-page}). Targets are grouped by the PSNR of the VGGT-$\Omega$ point cloud rasterized at the target view.}}
  \label{tab:appendix-geoerr}
  \small
  \begin{tabular}{lcccc}
    \hline
    Geometry of the target & Point-cloud PSNR & GTA & PRoPE & PAGE \\
    \hline
    Least accurate third & $< 19.1$ & 19.86 & 19.92 & \textbf{20.36} \\
    Middle third & $19.1$--$22.1$ & 23.84 & 23.91 & \textbf{24.59} \\
    Most accurate third & $> 22.1$ & 27.50 & 27.57 & \textbf{28.36} \\
    \hline
  \end{tabular}
\end{table}

\begin{table}[h]
  \centering
  \caption{\revA{\textbf{PSNR by share of fallback patches in the target} (RealEstate10K, 10K iterations, Table~\ref{tab:ablation-page}).}}
  \label{tab:appendix-fbshare}
  \small
  \begin{tabular}{lcccc}
    \hline
    Fallback patches & Share of targets & GTA & PRoPE & PAGE \\
    \hline
    $< 2\%$ & $85.7\%$ & 24.47 & 24.53 & \textbf{25.18} \\
    $2$--$10\%$ & $9.2\%$ & 20.53 & 20.59 & \textbf{21.26} \\
    $10$--$20\%$ & $2.9\%$ & 18.25 & 18.42 & \textbf{18.86} \\
    $\geq 20\%$ & $2.3\%$ & 15.96 & 16.07 & \textbf{16.46} \\
    \hline
  \end{tabular}
\end{table}

\section{Additional Comparisons}
\label{sec:appendix-additional}
\revA{\textbf{LagerNVS with a fine-tuned encoder.}
In Sec.~\ref{sec:exp-many-view}, LagerNVS uses a frozen VGGT-$\Omega$ encoder so that its number of trainable parameters is comparable to RaViS.
Starting from this model, we fine-tune the encoder jointly for 4K more iterations with the training setup of Sec.~\ref{sec:exp-many-view}, alongside a control that continues with the frozen encoder.
Table~\ref{tab:appendix-lager-ft} shows that, within these iterations, fine-tuning the encoder leaves LagerNVS nearly unchanged.

\textbf{Runtime.}
Table~\ref{tab:appendix-runtime} reports the inference time per scene on DL3DV for different numbers of context views.
LVSM takes only the camera poses from the GFM, while RaViS and PVSM also predict the context depth and project it to the target view, which accounts for most of the difference.}

\begin{table}[h]
  \centering
  \caption{\revA{\textbf{LagerNVS with a frozen or fine-tuned encoder} on the DL3DV test set (PSNR).}}
  \label{tab:appendix-lager-ft}
  \small
  \begin{tabular}{lcccc}
    \hline
    Method & Trainable params & 2 views & 4 views & 16 views \\
    \hline
    LagerNVS, frozen encoder (Sec.~\ref{sec:exp-many-view}) & 196M & 15.91 & 17.43 & 19.92 \\
    LagerNVS, fine-tuned encoder & 1{,}104M & 15.88 & 17.40 & 19.89 \\
    RaViS & 205M & \textbf{16.97} & \textbf{19.15} & \textbf{22.68} \\
    \hline
  \end{tabular}
\end{table}

\begin{table}[h]
  \centering
  \caption{\revA{\textbf{Inference time per scene} in seconds on DL3DV ($256{\times}448$, 4 target views, one NVIDIA B200 GPU).}}
  \label{tab:appendix-runtime}
  \small
  \begin{tabular}{lcccc}
    \hline
    Method & 2 views & 8 views & 16 views & 32 views \\
    \hline
    LVSM & 0.15 & 0.40 & 0.86 & 2.27 \\
    LagerNVS & 0.20 & 0.50 & 0.94 & 2.01 \\
    PVSM & 0.23 & 0.67 & 1.48 & 3.94 \\
    RaViS & 0.26 & 0.71 & 1.46 & 3.55 \\
    \hline
  \end{tabular}
\end{table}

\section{Controlled Geometry Perturbations}
\label{sec:appendix-perturb}
\begin{figure}[h]
  \centering
  \includegraphics[width=\textwidth]{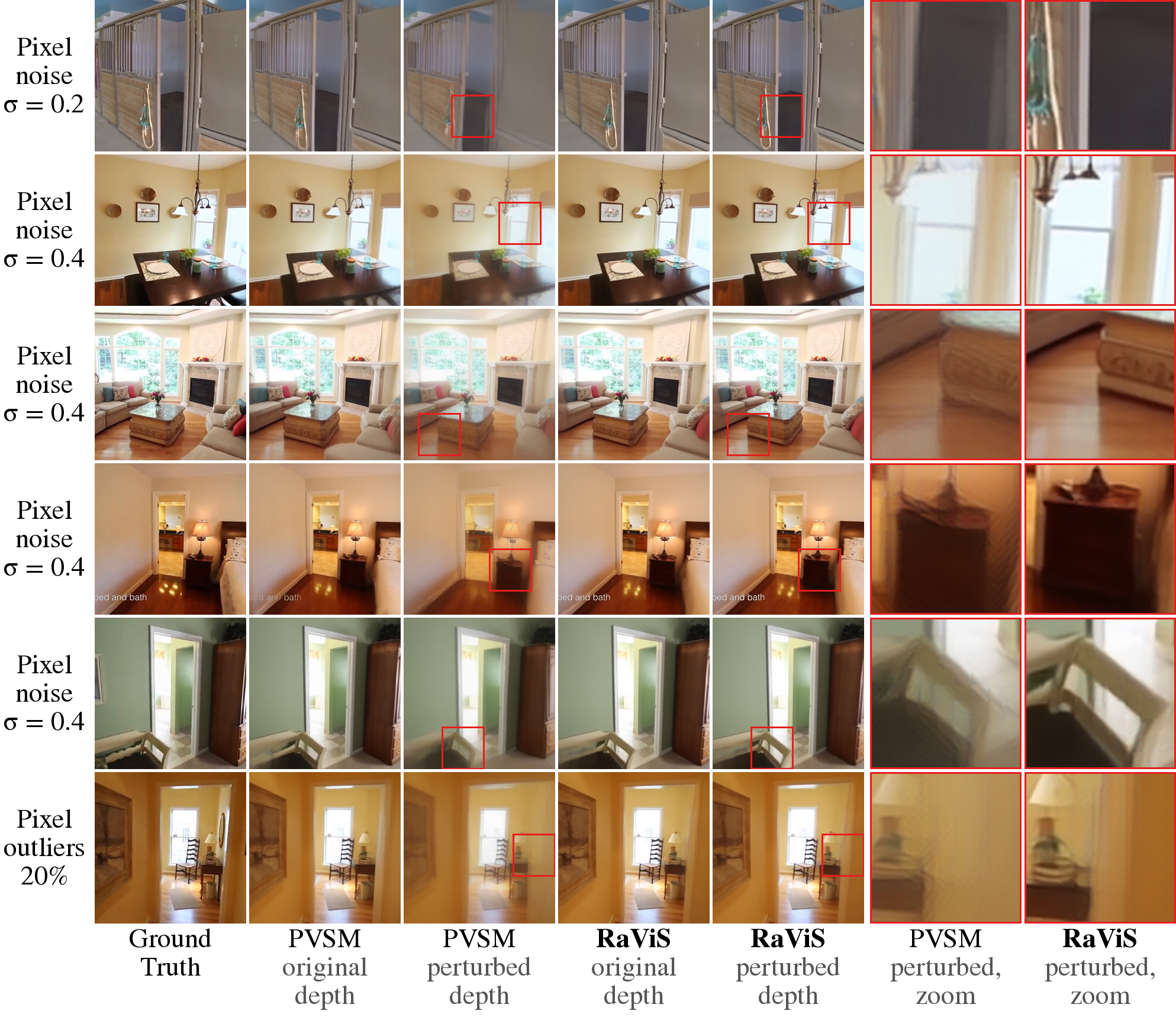}
  \caption{\revA{\textbf{Synthesis from perturbed GFM depth} (RealEstate10K). Each row applies the perturbation on the left with the same seed to both models. The red boxes mark the region where the error of PVSM most exceeds that of RaViS, enlarged on the right. PVSM duplicates and smears edges under the perturbed depth, while RaViS stays close to its result from the original depth.}}
  \label{fig:appendix-perturb}
\end{figure}

\revA{We perturb only the GFM geometry while keeping the camera poses and the latent features fixed, and compare RaViS with PVSM, whose learned synthesizer is conditioned on a point-cloud rendering of the same kind of geometry.
Both models receive identical perturbations through fixed random seeds, on 600 RealEstate10K scenes drawn evenly from the three overlap ranges.
We apply low-frequency depth errors that smoothly rescale the context depth over large regions (a log-depth field on an $8{\times}8$ grid), block outliers ($16{\times}16$-pixel blocks scaled by $0.33$ to $3$), per-pixel log-normal depth noise, per-pixel outliers, and the removal of target anchors, where the projected depth of randomly chosen $8{\times}8$ target patches is set to zero so that RaViS falls back to the camera center and PVSM receives an empty point-cloud rendering there.
Table~\ref{tab:appendix-perturb} shows that RaViS gives the highest quality under every perturbation, by 1.1 to 3.4\,dB PSNR.
Per-pixel errors are largely averaged out within the patch anchors of RaViS but remain as speckles in the point-cloud rendering, so the LPIPS increase of RaViS at the strongest level is $3$ to $5\times$ smaller than that of PVSM ($+0.018$ vs.\ $+0.093$ for depth noise, $+0.010$ vs.\ $+0.028$ for outliers).
Fig.~\ref{fig:appendix-perturb} shows that these perturbations make PVSM duplicate or smear edges, while RaViS keeps the structures sharp.}

\begin{table}[h]
  \centering
  \caption{\revA{\textbf{PSNR under controlled perturbations of the GFM geometry} on 600 RealEstate10K scenes, with poses and latent features fixed. Levels are listed from weak to strong.}}
  \label{tab:appendix-perturb}
  \small
  \begin{tabular}{lcc}
    \hline
    Perturbation & RaViS & PVSM \\
    \hline
    None & \textbf{28.28} & 26.27 \\
    Low-frequency depth error, $\sigma = 0.05 / 0.1 / 0.2$ & \textbf{27.93 / 27.34 / 26.26} & 26.13 / 25.80 / 25.18 \\
    Block outliers, 5 / 10 / 20\% & \textbf{27.98 / 27.65 / 27.05} & 26.17 / 26.04 / 25.75 \\
    Pixel depth noise, $\sigma = 0.1 / 0.2 / 0.4$ & \textbf{27.38 / 26.87 / 25.88} & 25.37 / 24.36 / 22.50 \\
    Pixel outliers, 5 / 10 / 20\% & \textbf{27.55 / 27.22 / 26.69} & 25.89 / 25.56 / 24.90 \\
    Target anchors removed, 10 / 30 / 50\% & \textbf{28.22 / 28.02 / 27.72} & 26.22 / 26.07 / 25.84 \\
    \hline
  \end{tabular}
\end{table}

\section{Training with Perturbed Geometry}
\label{sec:appendix-depthaug}
\revB{%
The perturbations of Appendix~\ref{sec:appendix-perturb} can also be applied during training to reduce the dependence on geometry errors.
We train the PAGE model of Table~\ref{tab:ablation-page} (10K iterations) once as is and once with perturbed context depth.
During training, each context view is perturbed with probability $0.5$, by either a low-frequency depth error with $\sigma \sim U(0, 0.2)$ or block outliers on a share $\rho \sim U(0, 0.2)$ of the blocks, chosen with equal probability, while the poses and the latent features are left unchanged.
Table~\ref{tab:appendix-depthaug} shows that training with perturbed depth reduces the PSNR drop at the strongest level from $1.11$ to $0.54$\,dB for low-frequency errors and from $0.93$ to $0.29$\,dB for block outliers, at a cost of $0.10$\,dB on unperturbed depth.}

\begin{table}[h]
  \centering
  \caption{\revB{\textbf{Training with perturbed depth} (RealEstate10K, 10K iterations, PSNR on the 600 scenes of Table~\ref{tab:appendix-perturb}).}}
  \label{tab:appendix-depthaug}
  \small
  \begin{tabular}{lccccccc}
    \hline
     & & \multicolumn{3}{c}{Low-frequency depth error, $\sigma$} & \multicolumn{3}{c}{Block outliers} \\
    Training & None & 0.05 & 0.1 & 0.2 & 5\% & 10\% & 20\% \\
    \hline
    Without perturbation & \textbf{24.44} & \textbf{24.30} & 24.01 & 23.33 & 24.21 & 23.96 & 23.51 \\
    With depth perturbation & 24.34 & 24.29 & \textbf{24.16} & \textbf{23.80} & \textbf{24.29} & \textbf{24.22} & \textbf{24.05} \\
    \hline
  \end{tabular}
\end{table}

\section{Additional Qualitative Results}
\label{sec:appendix-qualitative}
\begin{figure}[h]
  \centering
  \includegraphics[width=\textwidth]{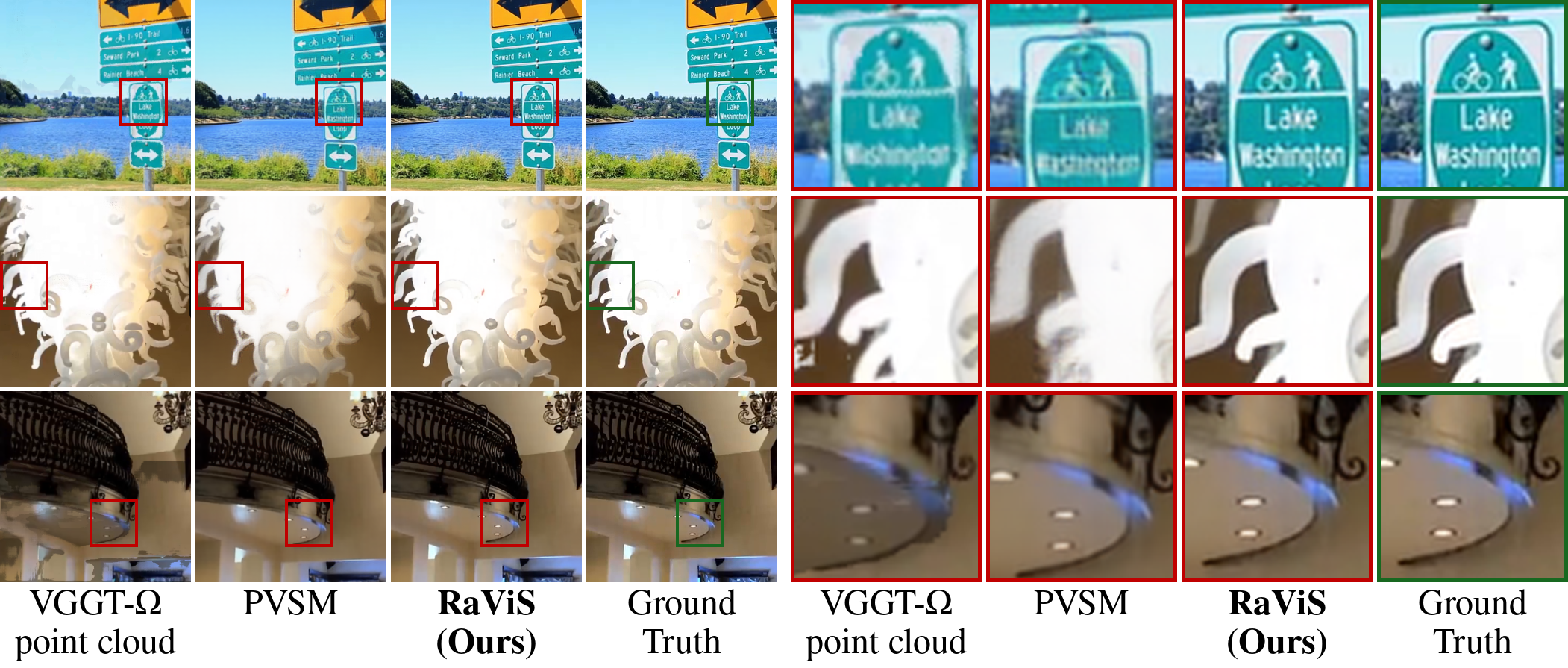}
  \caption{\revB{\textbf{Synthesis where the GFM geometry is wrong} (RealEstate10K, GFM-estimated poses). The first column renders the VGGT-$\Omega$ point cloud, built from the same depth and poses that RaViS receives, at the target view, and the right half enlarges the boxed regions. Where the point cloud blurs or duplicates the sign, the sculpture, and the ceiling lights, PVSM inherits these errors, whereas RaViS recovers the correct structure.}}
  \label{fig:geo-error-zoom}
\end{figure}

\revB{Fig.~\ref{fig:geo-error-zoom} shows RealEstate10K targets on which the GFM geometry is clearly wrong. The VGGT-$\Omega$ point cloud rendered at the target view shows floaters, duplicated edges, and misplaced structures. PVSM, which conditions its synthesizer on this rendering, blurs these regions or partly copies the errors. RaViS receives the same depth and poses but synthesizes the correct structure, reaching 29.6\,dB PSNR in the zoomed regions against 15.2\,dB for the point cloud and 14.1\,dB for PVSM.}

\begin{figure}[p]
  \centering
  \includegraphics[width=\textwidth]{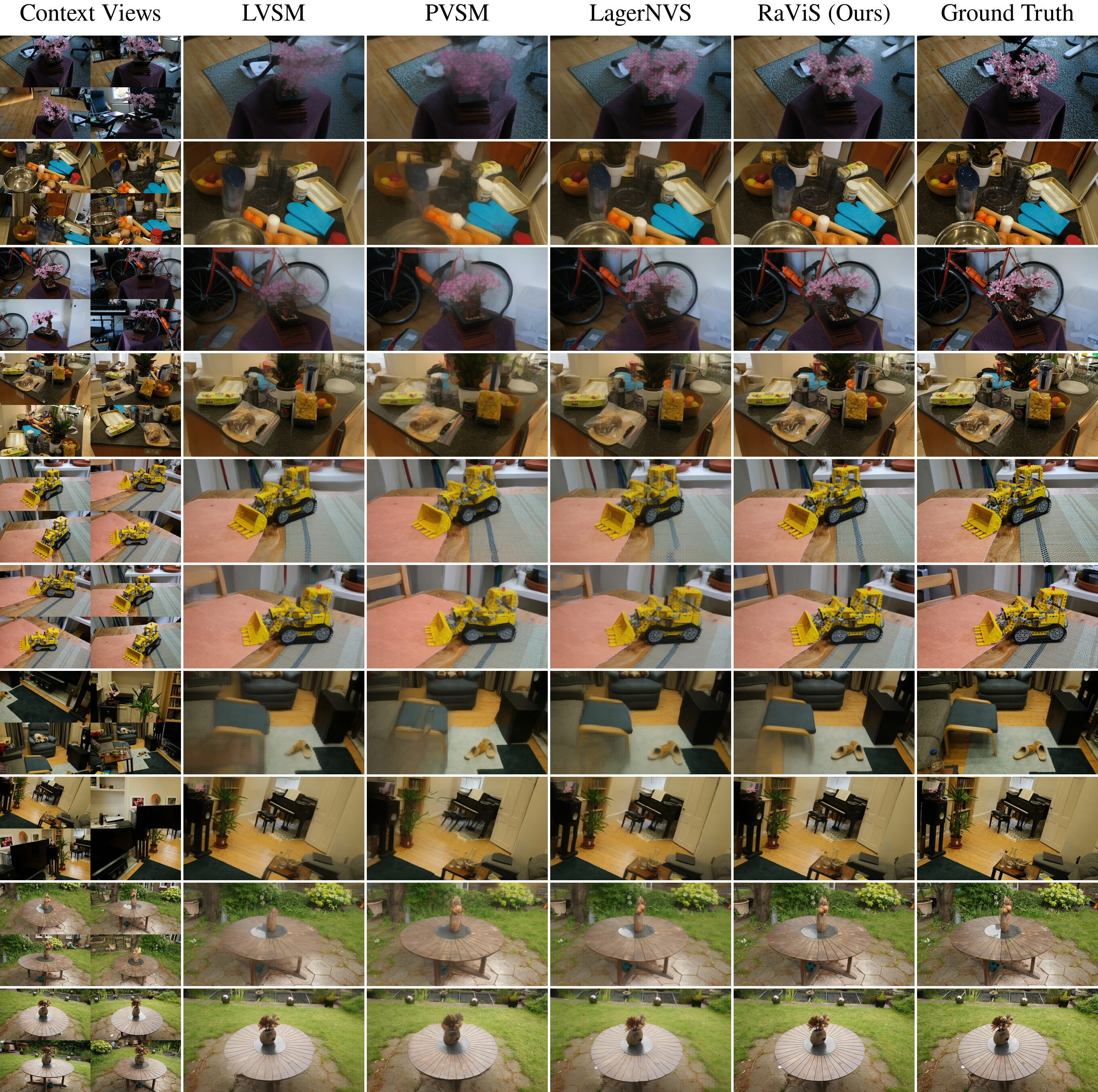}
  \caption{\textbf{Zero-shot qualitative results on MipNeRF360} with 4 context views.}
  \label{fig:appendix-qual-mipnerf360}
\end{figure}

\begin{figure}[p]
  \centering
  \includegraphics[width=\textwidth]{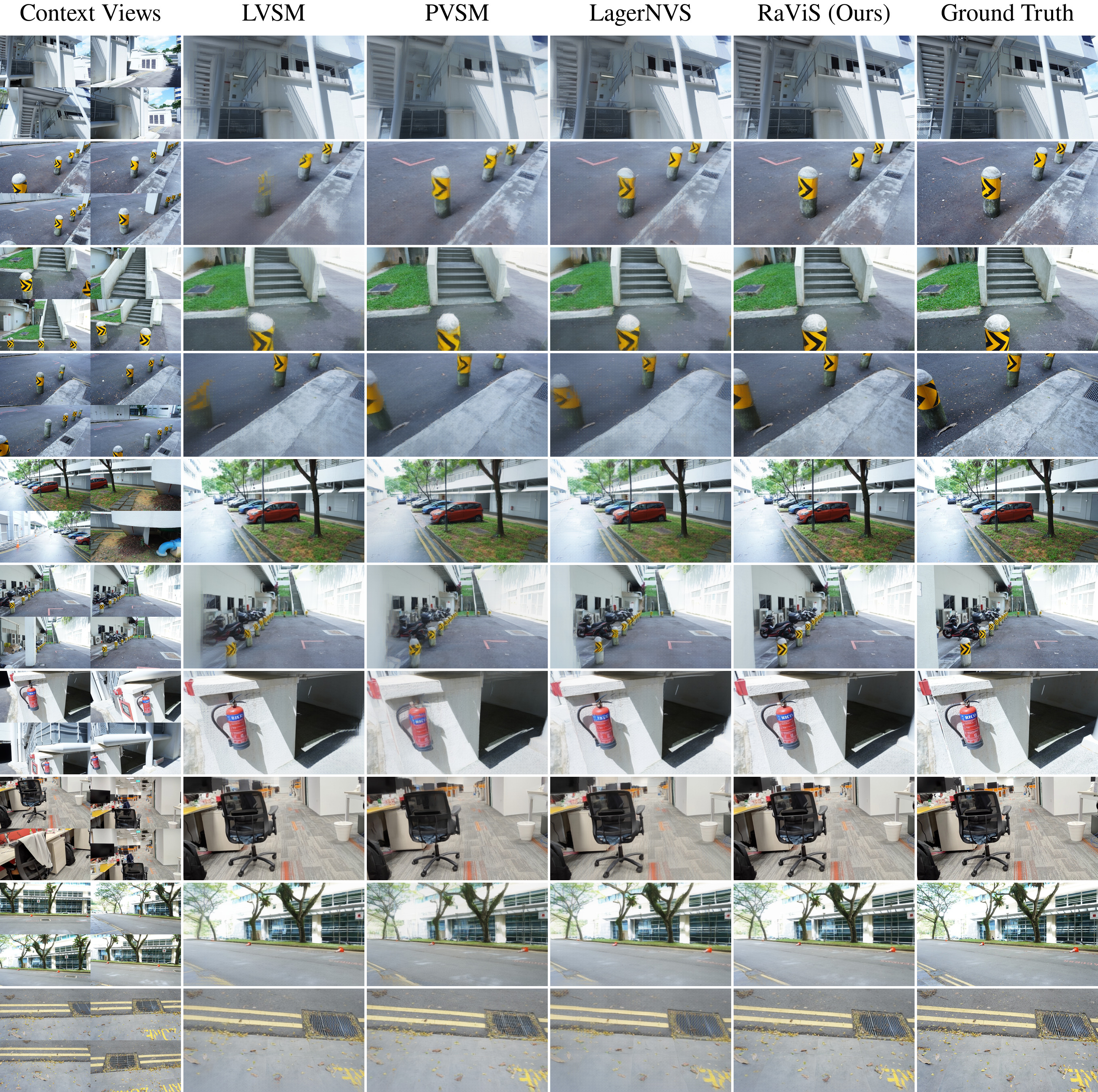}
  \caption{\textbf{Zero-shot qualitative results on Free} with 4 context views.}
  \label{fig:appendix-qual-free}
\end{figure}

\begin{figure}[p]
  \centering
  \includegraphics[width=\textwidth]{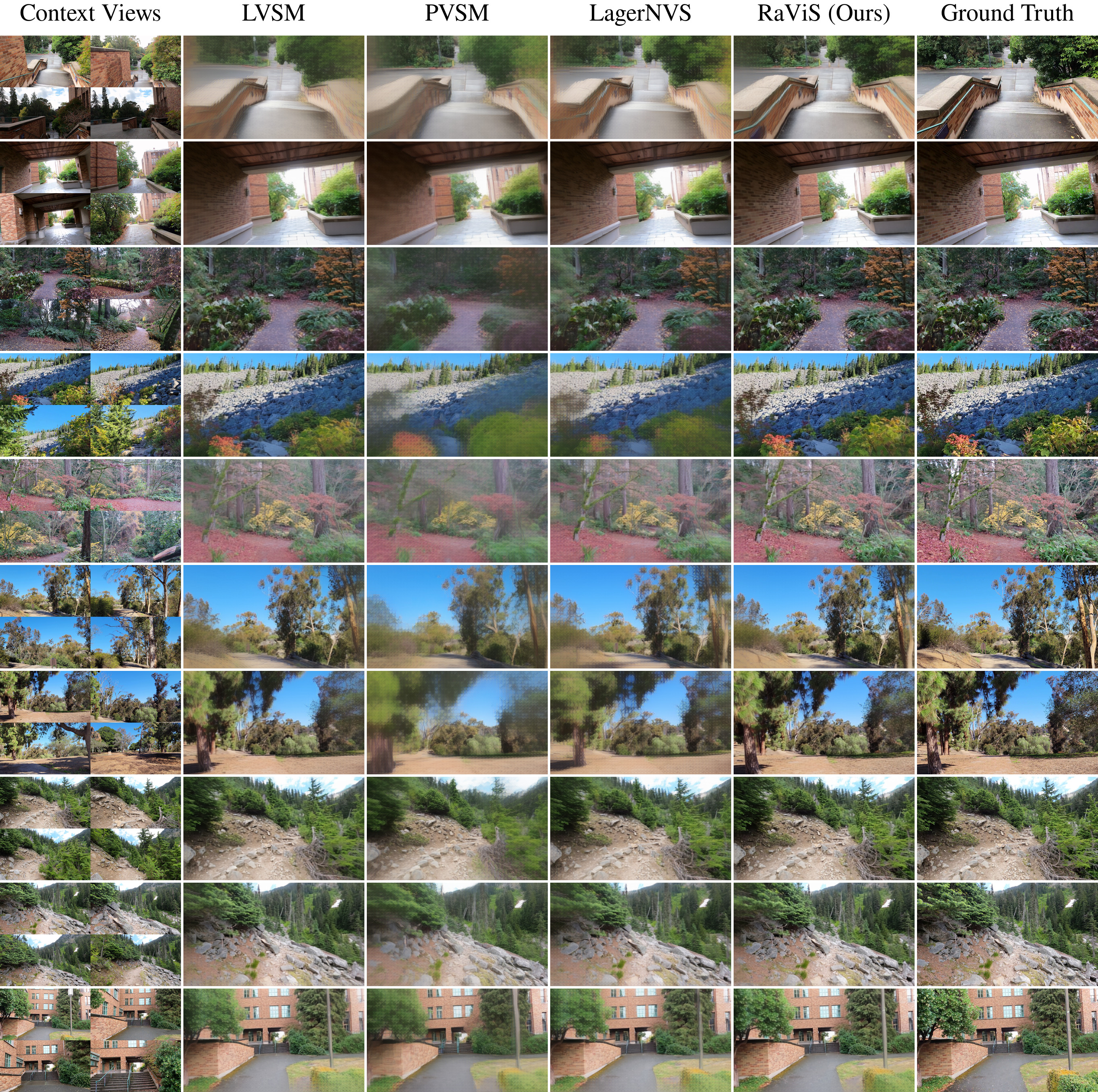}
  \caption{\textbf{Zero-shot qualitative results on Hike} with 4 context views.}
  \label{fig:appendix-qual-hike}
\end{figure}

Figs.~\ref{fig:appendix-qual-mipnerf360}, \ref{fig:appendix-qual-free}, and~\ref{fig:appendix-qual-hike} show zero-shot results of the DL3DV-trained models on MipNeRF360, Free, and Hike under the protocol of Table~\ref{tab:zeroshot}, in which each target is rendered from its 4 nearest context views at $256\times448$.
The first column shows these context views.
We show targets on which RaViS improves most over the strongest baseline in LPIPS, excluding targets on which PVSM fails entirely, with at most two widely separated targets per scene (three for Hike).
The baselines blur thin and high-frequency structures such as the posts in Free and the foliage in Hike, \revA{while RaViS keeps them sharper than the baselines, although fine foliage remains blurry.}

\end{document}